\documentclass[pmlr,twocolumn,10pt]{jmlr} 

\mlhtrack{proceedings}

\newif\iffinal
\finalfalse  

\iffinal
    \ifmlhneedspmlr
      \jmlrvolume{XXX}
      \jmlryear{2026}
    \fi
    \ifmlhfindings \jmlrproceedings{}{ML4H 2026 - Findings Track}\fi
    \ifmlhdemo     \jmlrproceedings{}{ML4H 2026 - Demo Track}\fi
    \jmlrworkshop{Machine Learning for Health (ML4H) 2026}
\else
    \jmlrproceedings{}{Submitted to ML4H 2026: \mlhtrackname}
    \jmlrworkshop{Machine Learning for Health (ML4H) 2026}
\fi

\usepackage{booktabs}
\usepackage{siunitx}

\usepackage{float}

\usepackage[switch]{lineno}

\theorembodyfont{\upshape}
\theoremheaderfont{\scshape}
\theorempostheader{:}
\theoremsep{\newline}

\title[Modelling ML-Driven Detection of High-Risk Emergency Department Visits]{Modelling Systemic Effects of Detecting and Reclassifying Under-Triaged Patients in a Pediatric Emergency Department}

\author{%
 \Name{Helena Coggan} \Email{helena.coggan@childrens.harvard.edu}\\
 \Name{Nathan Georgette} \Email{nathan.georgette@childrens.harvard.edu}\\
 \Name{Anne Bischops} \Email{anne.bischops@childrens.harvard.edu}\\
 \Name{Guilherme S. Imai Aldeia} \Email{guilherme.imaialdeia@childrens.harvard.edu}\\
 \Name{William G. La Cava} \Email{william.lacava@childrens.harvard.edu}\\
 \addr Computational Health Informatics Program, Boston Children's Hospital, Boston, MA, USA
}

\begin{document}

\maketitle

\ifmlhdemo\else
\begin{abstract}
Emergency department [ED] triage methods are imperfect and may mistakenly classify critically ill patients as `non-urgent'. ML-driven identification of under-triaged patients may prevent delays in life-saving care. Here we analyze a cohort of more than 200k visits to a large urban pediatric emergency department over four years. We use gradient-boosted tree methods to predict life-threatening deterioration in patients initially triaged as non-urgent (AUROC 0.80 [95\% CI 0.78-0.81]). Such a model could be used in real-world EDs to reclassify flagged non-urgent patients as urgent. In deployment, however, this reclassification comes at a cost: if too many patients are up-triaged, this will increase competition for finite clinician attention and risk overall delays in care. To assess these tradeoffs, we present a novel discrete event modelling framework to simulate prospective deployment of our model at triage across two years of retrospective ED visits. Our simulations identify risk thresholds at which the model could be used without creating bottlenecks in the system: for instance, at a sensitivity of 35\% and specificity of 94\%, up-triaging of model-identified patients increased the average ED stay by less than 5 minutes. These results suggest that many cases of critical deterioration in the pediatric emergency department could be prevented through closer monitoring without large downstream effects on patient flow.
\end{abstract}
\begin{keywords}
emergency department, gradient boosting, crowding, simulation, deployment, pediatrics, discrete event modelling
\end{keywords}
\fi

\ifmlhneedsstatements
\paragraph*{Data and Code Availability}

This was a retrospective observational study using routinely collected data from the emergency department of a large urban pediatric medical center (Boston Children's Hospital). Data is not publicly available due to data privacy laws. Code is publicly available at \url{github.com/hcoggan/decompensation-prediction}.

\paragraph*{Institutional Review Board (IRB)}
This research was approved by the Institutional Review Board (IRB) at Boston Children's Hospital (IRB \#P00048571) under a waiver of informed consent, as this was a retrospective, observational study on de-identified data. 
\fi

\section{Introduction}
\label{sec:intro}

Emergency departments [EDs] are fast-paced environments in which critically ill patients must be identified and treated quickly. Patients arriving at an emergency department [ED] are triaged at arrival to determine their need for care. Rapid and accurate triage is especially important in pediatric emergency care because of the speed and severity with which children can deteriorate \citep{frazier_pediatric_2011, hazinski_nursing_2012}.

In the US, triage nurses generally use the Emergency Severity Index to assign acuity levels to patients \citep{Wuerz2000, wolfEmergencySeverityIndex2023}. This is a five-level system ranging from ESI 1 (patient requires immediate life-saving intervention) to ESI 5 (patient will likely require no hospital resources and can safely wait to be seen). In many EDs, patients with lower-acuity triage scores are treated in a separate `fast track room' to improve patient flow \citep{wright_fast_1992}. By design, these patients are monitored less closely and generally wait longer to be seen than patients with high-acuity triage scores. This can lead to life-threatening delays in care when patients with severe conditions are misclassified as `non-urgent' at triage (generally ESI 3-5) \citep{sax_emergency_2025, sax_association_2026}. It is therefore vital that high-acuity patients are correctly identified during the triage process, and receive triage scores that reflect their risk of deterioration.

Though widely used, ESI-based triage methods have a number of well-documented imperfections. The ESI system is deliberately coarse, designed to assign patients to a small number of categories to simplify resource allocation in a high-pressure environment, and impose large differences on patients (whose real clinical risk varies continuously) at the borders between triage acuity levels. In theory, ESI levels are assigned according to a strict protocol depending on symptoms, vital signs and anticipated resource needs \citep{wolfEmergencySeverityIndex2023}. However, the guidelines leave some room for clinical judgment and previous work has found that ESI scores can be influenced by a patient's race, ethnicity and language \citep{Dennis2021, Metzger2022, Joseph2022}. More generally, ESI scores vary significantly between triage nurses \citep{alpertSimulatedEvaluationTwo2013, Wolf2025} and hospital sites: in one comparison of US pediatric EDs, about a quarter of visits were assigned to ESI-5 at one site, but the category was almost never used at another \citep{mila_benefit_2026}. These differences can drive both under- and over triage of ED patients, which are common in pediatric ED populations \citep{geanacopoulos_pediatric_2025}. Accurate machine learning (ML) methods deployed at triage may reduce unwarranted variations and improve identification of high-risk pediatric patients.

In this work, we focus on identifying under-triaged pediatric patients: those who were classified as ‘non-urgent’ at triage (ESI 3-5) but experienced critical deterioration later in their stay (severe hypotension, hypoxia, intubation, ICU transfer or death). A clinical decision support tool to predict deterioration risk at triage could, if deployed in a real ED, prompt the nurse to `up-triage' a patient (i.e. reassign them to ESI 2, requiring clinician evaluation within 15 minutes). However, deterioration amongst non-urgent patients is a rare event and even a very accurate model would likely produce a large number of false alarms for every patient accurately detected. Up-triaging too many patients may have adverse system-wide effects: if \textit{every} patient is classified as `urgent', then in effect none of them are, because clinician attention is finite and the purpose of the triage system is to preferentially allocate care to sicker patients. In addition to causing delays for urgent patients, high levels of up-triaging would push remaining non-urgent patients further down the queue and lengthen ED stays overall. The challenge then becomes not just how to develop a clinical decision support tool to identify high-risk `non-urgent' patients, but how to deploy it in the real world to avoid overwhelming already-overcrowded EDs \citep{rabinSolutionsEmergencyDepartment2012, morley_emergency_2018}.

Motivated by these challenges, we analyze a large dataset of visits to a US pediatric ED and identify critical deterioration within a subset of visits initially classified as non-urgent. We use XGBoost to predict clinical deterioration risk from information available at triage using a 50/50 chronological split of visits. We observe good discrimination (AUROC 0.80 [95\% CI 0.78-0.81]) but a high number needed to screen (NNS): for instance, to catch half of all deteriorations requires 26 up-triages per critically ill patient. To assess whether and how this tool could be feasibly deployed, we design a simulation framework to assess the system-wide consequences of up-triaging patients at a given deterioration risk threshold. Observing that ED length of stay [LOS] is log-normally distributed, we fit a log-linear model to quantify the effect on ED LOS of up-triaging a given patient, as well as the effect \textit{on other concurrent visits} of having to compete for hospital resources with an additional up-triaged patient. We then retrospectively simulate the effect of deploying the model in our test cohort at a given risk threshold \(r\), using a discrete-event model to capture interaction effects between patients. Our simulations suggest that, across two years of visits, our CDS tool could have been deployed at a sensitivity of 35\% and specificity of 94\% without increasing the average visit by more than five minutes; urgent admissions would be delayed by an average of 20 minutes, a mean increase of 2.2\%. At this threshold the fraction of visits lasting 8 hours or longer-- the generally accepted definition of a `prolonged stay' \citep{haimovich_prolonged_2025}-- would increase very little, from 15.7\% to 16.2\%. We present this pipeline-- validating a clinical decision support tool with a novel discrete-event modelling framework to capture second-order effects of its deployment-- as a general method to assess the feasibility of ML tools in health, and suggest that similar studies could to inform the risk thresholds used in prospective clinical trials.

\section{Related Work}

Over the last two decades, a variety of ML methods have been developed to predict hospital outcomes, but have faced significant barriers to clinical deployment \citep{brink_predicting_2022}.  Common prediction targets include hospital admission from the emergency department \citep{Barak-Corren2017, hong_predicting_2018, Barak-Corren2021, Cava2023}, sepsis \citep{raita_emergency_2019, liu_interpretable_2025} and in-hospital deterioration or mortality \citep{levin_machine-learning-based_2018, perng_mortality_2019, fernandes_risk_2020, rust_deterioration_2023}. Such models, which are generally based on gradient-boosting or deep learning techniques, may fail to accurately capture critical illness by using definitions that exclude interventions performed in the ED itself. These patients may never be admitted to the ICU but are likely to have been under-triaged if they were initially classified as non-urgent and monitored accordingly. Our work focuses on identifying and intervening on such patients.


In this study, our intended tool would prompt a nurse to up-triage a patient as soon as possible after the triage process takes place, and so we limit our inputs to information collected within 30 minutes of the patient's arrival. As this requires a one-time binary prediction, we use gradient-boosted classification algorithms on structured data, which have previously been shown to perform well in predicting ED outcomes \citep{Barak-Corren2017, raita_emergency_2019,  Barak-Corren2021, poursoltan_prospective_2025, strutz_machine_2025}.

Perhaps most relevantly to our current work, \cite{ha_early_2026} used a number of ML models, including gradient-boosted trees and neural networks, to predict deterioration using information available at triage at a large urban pediatric ED (not ours). These authors considered critical care interventions amongst all ED patients (except those triaged at ESI 1, many of whom will have required such interventions at arrival), not simply those classified as non-urgent. Practically speaking this model, if implemented, would replace the existing ESI system, or at least split existing ESI levels into more fine-grained categories (`high-risk ESI 2', `low-risk ESI 2', `high-risk ESI 3', and so on). This approach would face significant practical barriers within EDs which are currently designed around the five-level ESI system. By focusing on `non-urgent' patients, we can create models whose predictions are actionable within the existing ESI system (by up-triaging `non-urgent' patients to ESI 2). Further, these authors assessed their model counterfactually by assuming that timestamps would be swapped between patients, and evaluated their model's impact \textit{only on patients who received critical care interventions}. Such evaluations ignore the system-wide effects of real-world deployment, including effects on other patients who may well have been extremely ill and who would face delays in care under the counterfactual systems. Here, we use discrete-event simulations of patient flow \citep{doudareva_discrete_2022} to evaluate our model's effect on all patients. 

\section{Data}
\subsection{Preprocessing}
This was a retrospective cohort study conducted on visits to the ED of a large urban pediatric medical center between January 2019 and May 2024. Available information included sex, gender (if different from sex), self-reported race, triage acuity score, age, weight, mode of arrival at ED, chief complaint (categorised based on the schema developed by \cite{Gorelick2005}), comorbidities diagnosed in the year preceding the visit, comorbidities diagnosed from the visit (categorised using the Pediatric Comorbidity Index developed by \cite{Sun2021}), vitals measured throughout the stay (heart rate, respiratory rate, blood pressure, blood oxygen), pain scores, Children's Hospital Early Warning Scores [CHEWS, used to predict deterioration in hospitalised patients and occasionally used in our ED when admission is likely], ED visits and/or admissions in the 30 days preceding the stay, insurance source, primary language, time of arrival (year, season, time of day, whether the visit falls on a weekend), crowding (i.e. the number of other patients present in the ED at the time of arrival), miles travelled to the hospital, state of origin, index of socio-economic deprivation, and whether or not the patient had been referred to the ED by a physician. Socio-economic deprivation was approximated using the Robert Graham Center's Social Deprivation Index associated with the patient's zip code \citep{GrahamCenter}. Distance travelled to the hospital was calculated on the assumption that a patient travelled from their home address. When predicting deterioration, all vitals measured after the first thirty minutes of the patient's stay were excluded, along with visit disposition and all resulting diagnoses, in order to ensure predictions were made with information available around the time of triage (and at latest within 30 minutes of arrival). Visits were excluded if they met any of the following criteria: missing unique visit identifier; missing patient identifier; no recorded sex; disposition recorded as `left without being seen' similar, or missing disposition with no associated vitals (suggesting departure before triage); or irreconcilable timestamps (e.g. departure time earlier than arrival time).

\subsection{Outcome definition}

After preprocessing, our dataset contained records of 305,963 visits (the `full cohort'). We were interested in predicting critical illness amongst patients who were under 18 at the time of arrival, were initially triaged as `non-urgent' (i.e. ESI score 3, 4, or 5), and had no unstable vital signs within the first 30 minutes of their visit (see below). A total of 211,243 visits met these criteria (the `screening cohort'). 

We sought to predict deterioration at least 60 minutes into the stay (i.e. at least 30 minutes after prediction time). Deteriorations occurring within 30 minutes of prediction time were not counted, to ensure a meaningful gap between prediction and outcome (i.e. to avoid label leakage, where a model's predictions unwittingly reflect real-time clinical suspicion instead of actually predicting future events). For the same reason, visits shorter than 60 minutes (3\% of the screening cohort) were not excluded in our screening cohort, to avoid conditioning on information (departure time) not known at the time of the prediction. Deterioration was identified if any of the following outcomes were observed in the patient's record: new unstable vital signs, intubation, or administration of vasoactives during the ED stay; ICU admission; or in-hospital death. Unstable vital signs included severe hypotension, defined as a systolic blood pressure at least 5 mmHg below the age-dependent PALS criterion for pediatric hypotension~\citep{haque_analysis_2007}, or severe hypoxia (SpO2 below 85\%). Intubation was inferred from the presence of intravenous rocuronium or etomidate in the patient's medication record. Vasoactives indicative of critical deterioration included intravenous epinephrine (a proxy for CPR), norepinephrine, dopamine, vasopressin, and milrinone. 

\subsection{Cohort description}

After filtering, the screening cohort comprised 211,243 visits from 126,184 unique patients. Critical deterioration occurred during 2,012 of these visits (1.0\%). 52.8\% of visits were from male patients. Visits were 30.7\% from Non-Hispanic White patients, 28.5\% Hispanic, 15.1\% Non-Hispanic Black, 11.0\% from patients of unknown race, 10.6\% Other race, 4.0\% Asian and 0.2\% Hispanic White. The median patient age was 5.3 years (IQR 2.0-11.0). 61.1\% of visits were assigned ESI 3 at triage, with 35.3\% allocated to ESI 4 and the remainder (3.6\%) ESI 5. The most common chief complaints (non-exclusive) were fever (15.3\%), extremity-related complaints (7.6\%), abdominal pain (7.1\%), vomiting (5.8\%) and cough (5.7\%). Over half of visits (54.1\%) had public insurance and most (77.8\%) spoke English as their preferred language; common alternatives included Spanish (12.9\%), Portuguese (2.2\%) and Arabic (1.3\%).

\section{Predicting critical deterioration}

Visits were split 50/50 chronologically into training and testing cohorts (roughly January 2019-September 2021 and Oct 2021-May 2024). We tested three different gradient-boosting classifiers to predict deterioration: XGBoost \citep{XGBoost}, CatBoost \citep{dorogush_catboost_2018} and LightGBM \citep{ke_lightgbm_2017}. We also included a small neural network (a multilayer perceptron), and a simple baseline logistic regression model trained on ESI score alone. All classifiers were tuned using 5-fold cross-validation, using 100 randomly chosen hyperparameter sets. Mean imputation was performed separately within the train and test cohort to handle missing values for the neural network (age-group-specific for heart rate, respiratory rate and weight). The best-performing XGBoost model (AUROC 0.80) was found to outperform the ESI-only baseline (0.65), CatBoost (0.69), LightGBM (0.74) and the neural network (0.79), and was chosen as the basis of our later simulations. This model showed good discrimination (see Table \ref{tab:model-performance}), with an AUROC of 0.80 (95\% CI 0.78-0.81) and an AUPRC of 0.06 (95\% CI 0.05-0.07). Given the baseline prevalence of 1.0\%, this suggests our model is roughly six times better at balancing precision and recall than random chance (AP Lift: 6.4 [5.3-7.5]).

\begin{table*}[htbp]
\small
\floatconts
  {tab:model-performance}
  {\caption{Discrimination and precision-recall performance of each model on
    the held-out (chronologically later) test set. AUROC: area under the
    receiver operating characteristic curve. AUPRC: area under the
    precision-recall curve. AP Lift: AUPRC divided by the test-set outcome
    prevalence, i.e. the precision-recall improvement over a random classifier.
    Values in parentheses are 95\% confidence intervals from 1000 bootstrap
    resamples of the test set; boldface marks the best-performing model on
    each metric.}}
  {%
  \begin{tabular}{lrrr}
  \toprule
   Model & AUROC & AUPRC & AP Lift \\
  \midrule
ESI LR (baseline) & 0.645 (0.634–0.654) & 0.013 (0.013–0.014) & 1.429 (1.416–1.486) \\
CatBoost & 0.692 (0.668–0.703) & 0.024 (0.021–0.028) & 2.629 (2.278–2.928) \\
LightGBM & 0.736 (0.716–0.747) & 0.035 (0.028–0.042) & 3.739 (3.081–4.459) \\
MLP & 0.788 (0.772–0.801) & 0.044 (0.036–0.050) & 4.675 (3.997–5.312) \\
XGBoost & \textbf{0.800 (0.783–0.813)} & \textbf{0.060 (0.050–0.071)} & \textbf{6.424 (5.330–7.511)} \\
  \bottomrule
  \end{tabular}
  }
\end{table*}

vitals are normalised according to arbitrarily delineated age groups. 

\begin{figure*}[htbp]
\floatconts
  {fig:shap-performance}
  {\caption{Post-hoc explanation of the deterioration prediction model. (a) SHAP values summarising the direction and relative magnitude of each feature's contribution to the predicted risk. (b) Partial dependence of predicted deterioration risk on mean heart rate/ weight and age. Contour lines describe the mean predicted risk, computed over 1000 randomly-selected visits with complete heart rate and weight information.
    (c) Number needed to screen (NNS, y-axis) as a function of sensitivity (x-axis), with bootstrapped 95\% confidence intervals.}}
  {%
      \subfigure[]{\label{fig:nns}%
      \includegraphics[width=0.3\linewidth]{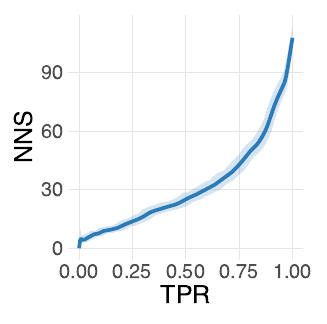}}%
    \subfigure[]{\label{fig:shap}%
      \includegraphics[width=0.4\linewidth]{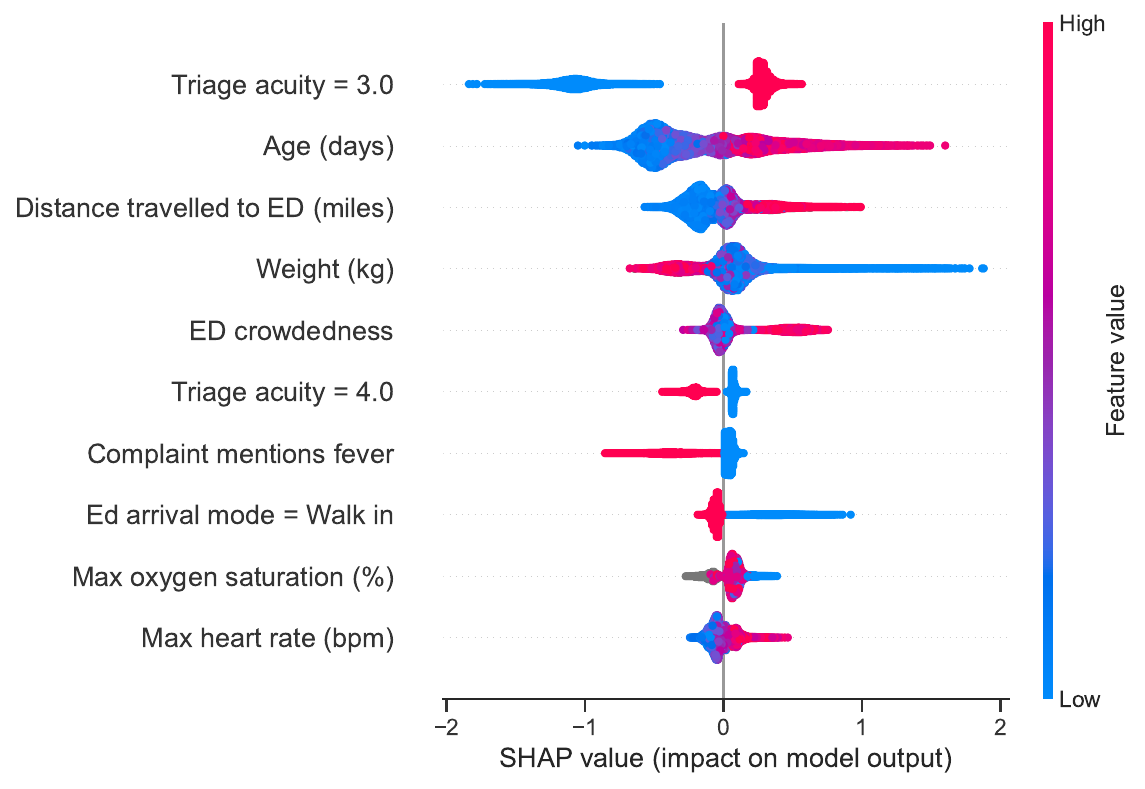}}%
    \\ \subfigure[]{\label{fig:pdp}%
      \includegraphics[width=0.6\linewidth]{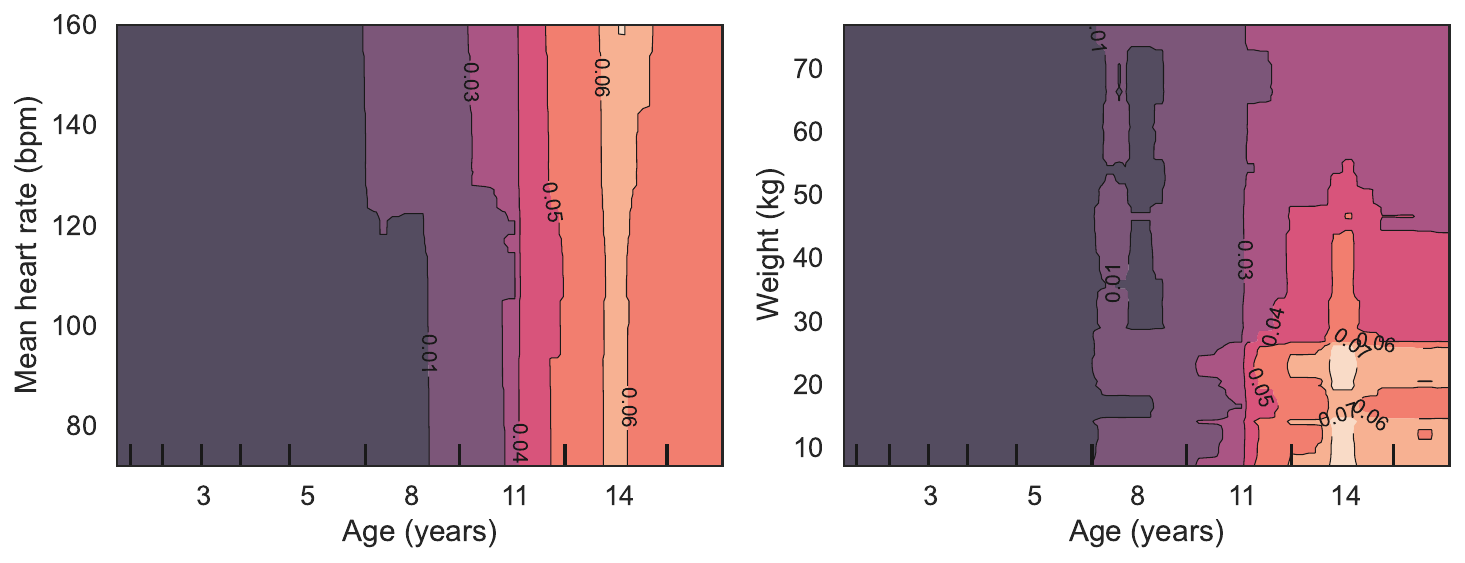}}%
  }
\end{figure*}


SHapley Additive exPlanations (SHAP values, \cite{lundberg_unified_2017}) suggested that the model was likelier to predict deterioration for patients with ESI level 3, for older children, and for those who lived far away from the ED (Figure \ref{fig:shap}). SHAP analysis suggested that complaints including `allergic reaction', `chronic disease', `other respiratory', `seizure' and `cough' were predictive of deterioration, along with previous diagnoses of congenital malformations, epilepsy, cardiovascular conditions or developmental delays.

We did not normalise vital signs by age group (the approach taken by \cite{Barak-Corren2017}, amongst others), as this tended to decrease model performance in early tests. However, partial dependence plots of the interactions between vital signs and age suggested that the model correctly inferred known clinical relationships between age and measured vital signs, worrying more about a low weight and elevated heart rate in older children (see Figure \ref{fig:pdp}). This suggests that predictions are improved when XGBoost is allowed to learn age-vital relationships on its own, and meaningful information is lost when vitals are normalised around arbitrary age cutoffs.

Given the low baseline prevalence of critical deterioration, real-world deployment of the model would result in a large number of false alarms (see Figure \ref{fig:nns}). At a sensitivity of 25\% we would need to up-triage 13.6 people to catch one critical deterioration; at 52\%, we would need 26.5; and at 75\% we would need 44.7. To better understand whether the model would be workable in practice, and at what sensitivity, we developed a simulation framework to assess the effects of these false alarms on system-level crowding. 

\section{Quantifying the effect of crowding on length of stay}

Predicting individual ED length of stay (LOS) is a notoriously difficult problem \citep{farimani_models_2024, vallee_patient-level_2026}. The duration of individual stays are affected by dynamic hospital-level factors including clinician availability, bed occupancy in specific units, the length of time required for particular lab tests, and so on. As we are interested in simulating the aggregate system-wide effects of deploying our deterioration risk model, we based our simulation on general, cohort-wide estimates of the effect of crowding levels and triage urgency. Unlike a simulation approach based on counterfactual ML-based predictions of ED LOS, this high-level approach allows us to quantify and report our simulation parameters.

When a patient is up-triaged from `non-urgent' to `urgent', this will directly affect their own length of stay and, later, indirectly affect the crowding levels experienced by other patients. We first aimed to quantify the effect of visit type (split by disposition into `urgent, admitted', `urgent, discharged', `non-urgent, admitted', and `non-urgent, discharged') and crowding levels on length of stay. Observing that ED LOS is approximately log-normally distributed, we fit a log-linear model to estimate the effects of visit type and crowding. Here we defined LOS as the duration between a patient's arrival time and their ED departure. The crowding experienced by a focal visit was defined as the number of patients in the ED at the time of arrival and was further split by visit type. If a visit has type \(s\) and duration \(T\), and the number of patients in the ED of type \(s'\) when that visit begins is \(N(s')\), we assumed LOS was distributed as:
\[log(T) \sim a_s + \sum_{s'}b_{s, s'}N(s') + ... \]
such that the duration was assumed to depend both on focal visit type (through \(a_s\)) and visit-type-dependent crowding interactions (through \(b_{s, s'}\)). These effects were further adjusted for temporal factors, demographic factors (race, sex, age group, insurance source, language, miles travelled to the hospital), and medical factors (presence of physician referral, ED arrival mode, number of previous recent admissions/ED visits, chief complaint, previous and visit diagnoses). This was not a prediction task, but was designed to extract generally applicable crowding effects for the purposes of counterfactual simulation. As such information not known at the time of triage was included, and our log-linear ED LOS model was fit on the full cohort (including both the train- and test-set period).

\begin{figure*}[htbp]
\floatconts
  {fig:sim-parameters}
  {\caption{Effect of visit type and crowding on emergency department (ED) length of stay (LOS). (a) Estimated relative change in LOS if a patient were reclassified from one visit type to another. In simulations only `non-urgent, admitted' to `urgent, admitted' and `non-urgent, discharged' to `urgent, discharged' would actually take place; other hypothetical `switches' are included for comparison. (b) Estimated effect on ED LOS of a focal visit (rows) from each additional concurrent patient of a given visit type present at arrival (columns). Values in parentheses show 95\% confidence intervals.}}
  {%
    \subfigure[Effect of switching visit type.]{\label{fig:switching}%
      \includegraphics[width=0.45\linewidth]{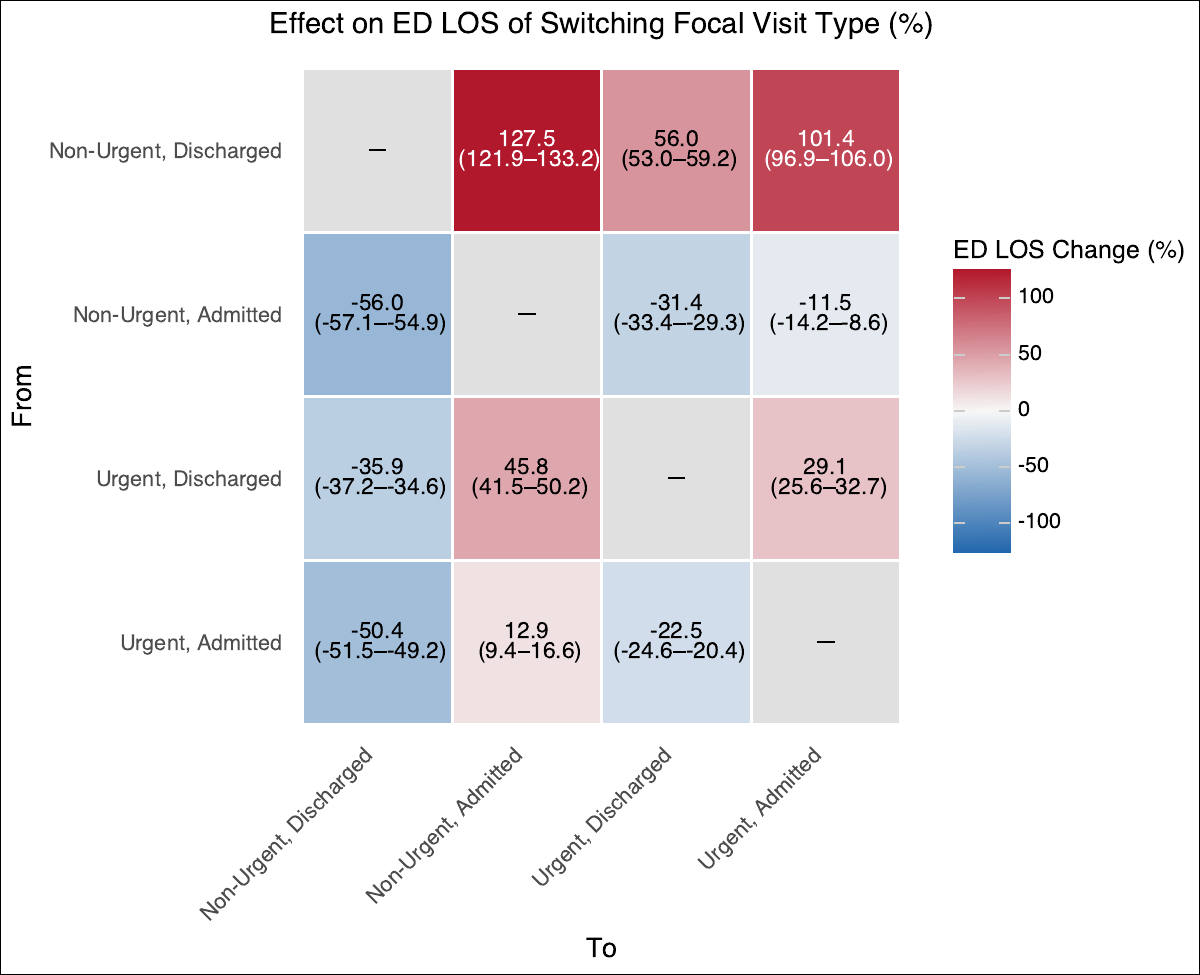}}%
          \subfigure[Effect of one additional concurrent visit (`crowding effects').]{\label{fig:crowding}%
      \includegraphics[width=0.45\linewidth]{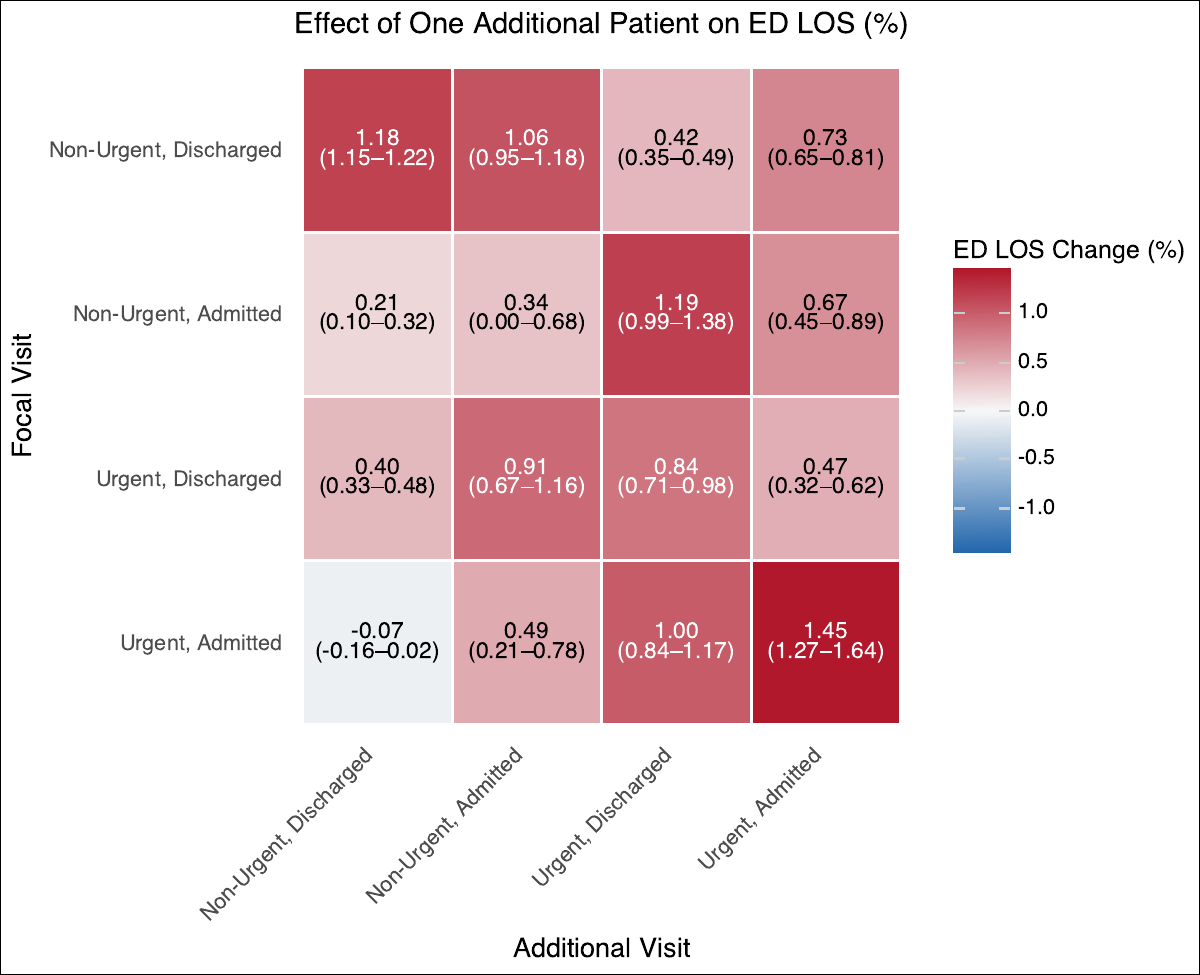}}%
      }

\end{figure*}

This approach allowed us to estimate the theoretical `switching effect' on ED LOS of switching patients from visit type \(s\) to \(s'\) to another (\(a_s'-a_s\), see Figure \ref{fig:switching}) and the `crowding effect' on a visit of type \(s\) of an additional visit of type \(s'\) (\(b_{s, s'}\), see Figure \ref{fig:crowding}). On average, we would expect that up-triaging a patient from non-urgent to urgent would reduce their stay by 11.5\% (95\% CI 8.6-14.2\%) if they were eventually admitted, and increase it by 56.0\% (53.0-59.2\%) if they were discharged (as urgent patients receive more thorough investigation before discharge). Crowding effects, unsurprisingly, were much smaller, but still significant between almost all visit types. The largest interaction effects were observed between urgent, admitted patients, each of whom would be expected to increase the other's length of stay by 1.45\% (1.27-1.64\%). Each additional urgent-discharged patient would be expected to increase an urgent-admitted patient's stay by 1.00\% (0.84-1.17\%), but non-urgent discharged patients had no significant effect on urgent-admitted patients. These results validated our intuition that up-triaging a large number of visits would increase competition amongst urgent patients for finite hospital resources, and delaying admission for the sickest patients. Motivated  by this, we designed a novel discrete-event model to quantify the effect of our deterioration-risk model on patient flow.

\section{Simulating deployment of the deterioration-risk model }

\begin{figure}[htbp]
\floatconts
  {fig:sim-design}
  {\caption{Schematic of the discrete-event modelling framework used to simulate model deployment at risk threshold \(r_0\). The \(i\)th visit has real-world arrival time \(a_i\), departure time \(d_i\), and urgency \(u_i\), and predicted deterioration risk \(r_i\).}}
  {%
      \includegraphics[trim={4.5cm 8cm 12.5cm 2cm},clip,width=0.9\linewidth]{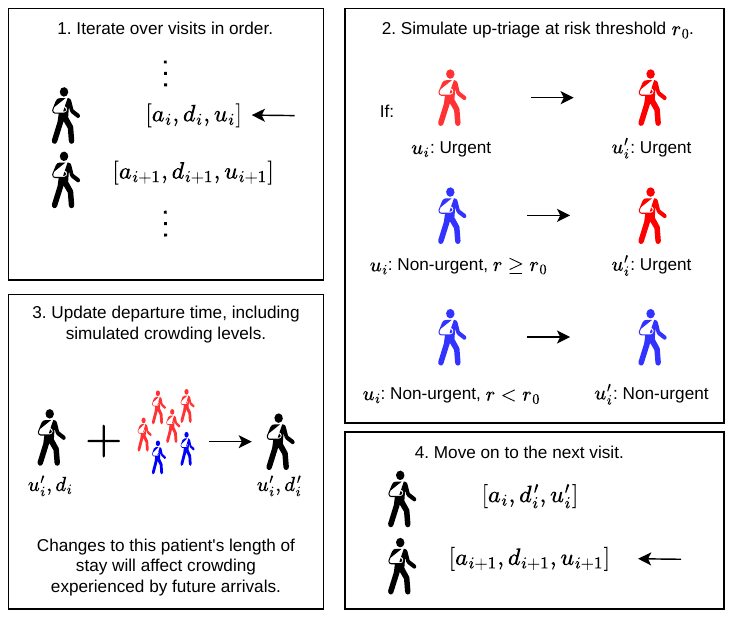}}%

\end{figure}

The workings of our discrete-event model are described in Figure \ref{fig:sim-design}. Beginning at the start of our test-set period, we iterated over all visits sequentially and simulated the effect of deploying our deterioration-risk model with an operational action threshold \(r_0\). Each non-urgent visit was reclassified as urgent if its predicted deterioration risk \(r_i \geq r_0\) and left as non-urgent otherwise. We assumed that disposition (admitted/discharged) was unchanged. We then generated a simulated ED LOS by multiplying the real-world ED LOS by a stochastic factor drawn from the coefficients calculated in Figure \ref{fig:sim-parameters}. This factor depended on whether the visit had been `switched' from its real-world visit type (only applicable to up-triaged patients) and on whether crowding had shifted from its real-world distribution (applicable to all visits, including originally-urgent visits, because of the downstream effects of previous up-triages).

\begin{figure*}[htbp]
\floatconts
  {fig:sim-outputs}
  {\caption{Simulated mean change in ED LOS (y-axis) when deploying the model at a given sensitivity (x-axis). Means are computed across 100 simulations with different random seeds. Left: mean change across all visits; middle: mean change split by real-world visit type; right: mean change split by simulated visit type (i.e. incorporating counterfactual uptriages).}}
  {%
      \includegraphics[trim={0cm 0cm 0cm 1cm},clip,width=\linewidth]{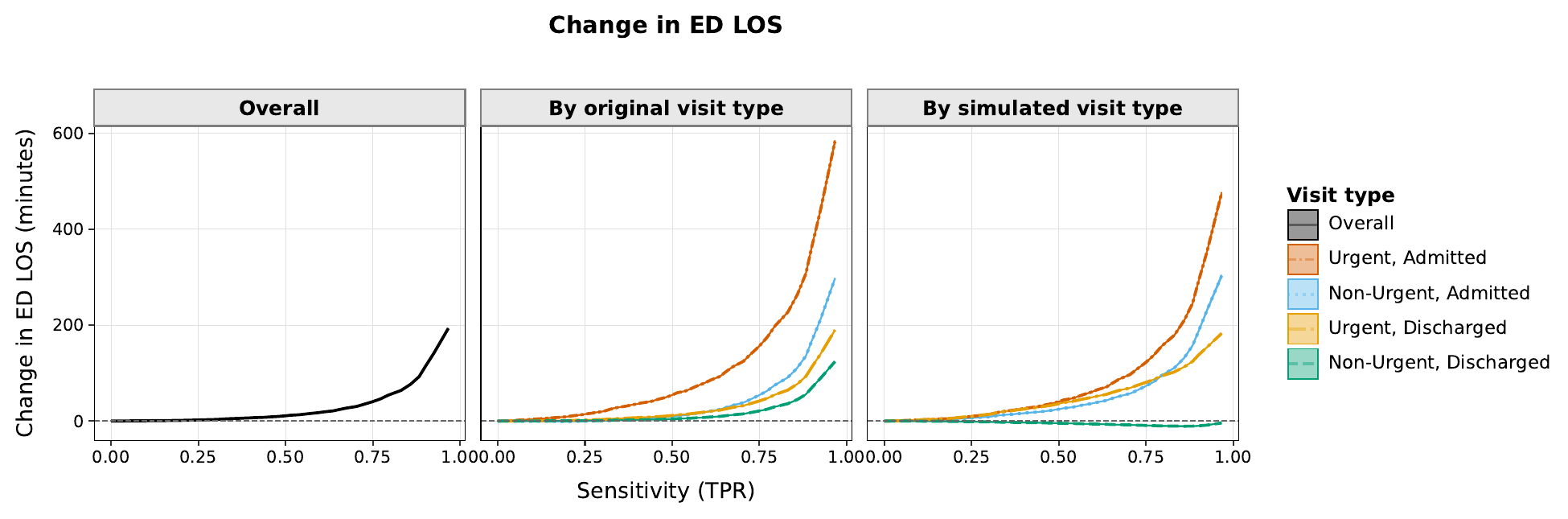}}%

\end{figure*}

We observed that up to a sensitivity of 35\%, effects on overall length of stay were minimal (less than 5 minutes on average and 20 for urgent-admitted patients; see Figure \ref{fig:sim-outputs}). At this threshold, the fraction of visits lasting 8 hours or longer increased only slightly, from 15.7\% to 16.2\%, and from 32.2\% to 34.3\% for urgent-admitted patients.

\section{Conclusions}

In this study we present a model designed to detect under-triaged patients in the pediatric ED. If deployed, this model could be used to reclassify flagged patients from `non-urgent' to `urgent', allowing closer monitoring and possibly preventing the critical deterioration events the model predicts. To avoid overwhelming the ED with too many urgent patients and allow efficient prioritization of hospital resources, we quantified the direct and indirect effects on ED LOS of up-triaging a large number of patients, and show that the model could be used to detect half of all critical deterioration events without creating system-wide bottlenecks. 

Our results suggested that the model would slightly speed up processing of discharged patients who were not up-triaged, as `fast track' rooms emptied out and more patients were classified to urgent pathways. However, \textit{admitted} patients who were still classified as non-urgent could expect increased delays at most risk thresholds, as they would be pushed further down the queue by a larger pool of urgent patients. 

Our study is single-site and has a number of limitations. For simplicity, we excluded patients who left without being seen or against medical advice, though this phenomenon would also be affected by crowding. To keep computational costs low, we assumed that deterioration risk itself was unaffected by crowding levels and so could be held constant across simulations. Future work could incorporate this feedback loop directly. Our discrete-event model assumed that the general effects of visit type and crowding extracted from a log-linear model could be applied to individual visits, which may not be appropriate to all contexts; hospitalists may be particularly interested in the model's downstream effects on, for example, cancer patients or those experiencing seizures. ED LOS models could also incorporate hospital-wide occupancy rates, NEDOCS scores, or staffing levels, none of which were available to us during this study. Nonetheless our study presents a novel framework for evaluating the feasibility of clinical decision support tools. In addition to the model itself, our simulated retrospective clinical trial approach could be useful in a variety of contexts beyond the emergency department.

\acks

Research reported in this publication was supported by the National Library of Medicine of the National Institutes of Health (NIH) Award R01LM014300. 
The content is the responsibility of the authors and does not necessarily represent the official views of NIH.

\bibliography{ed}

\begin{thebibliography}{42}
\providecommand{\natexlab}[1]{#1}
\providecommand{\url}[1]{\texttt{#1}}
\expandafter\ifx\csname urlstyle\endcsname\relax
  \providecommand{\doi}[1]{doi: #1}\else
  \providecommand{\doi}{doi: \begingroup \urlstyle{rm}\Url}\fi

\bibitem[Alpert et~al.(2013)Alpert, Lipsky, Hertz, Rieck, and Or]{alpertSimulatedEvaluationTwo2013}
Evan~A. Alpert, Ari~M. Lipsky, Dvora Hertz, Jonathon Rieck, and Jacob Or.
\newblock Simulated evaluation of two triage scales in an emergency department in {{Israel}}.
\newblock \emph{European Journal of Emergency Medicine}, 20\penalty0 (6):\penalty0 431, December 2013.
\newblock ISSN 0969-9546.
\newblock \doi{10.1097/MEJ.0b013e32835e2b42}.

\bibitem[Barak-Corren et~al.(2017)Barak-Corren, Fine, and Reis]{Barak-Corren2017}
Yuval Barak-Corren, Andrew~M. Fine, and Ben~Y. Reis.
\newblock Early prediction model of patient hospitalization from the pediatric emergency department.
\newblock \emph{Pediatrics}, 139, 5 2017.
\newblock ISSN 10984275.
\newblock \doi{10.1542/peds.2016-2785}.

\bibitem[Barak-Corren et~al.(2021)Barak-Corren, Chaudhari, Perniciaro, Waltzman, Fine, and Reis]{Barak-Corren2021}
Yuval Barak-Corren, Pradip Chaudhari, Jessica Perniciaro, Mark Waltzman, Andrew~M. Fine, and Ben~Y. Reis.
\newblock Prediction across healthcare settings: a case study in predicting emergency department disposition.
\newblock \emph{npj Digital Medicine}, 4, 12 2021.
\newblock ISSN 23986352.
\newblock \doi{10.1038/s41746-021-00537-x}.

\bibitem[Brink et~al.(2022)Brink, Alsma, van Attekum, Bramer, Zietse, Lingsma, and Schuit]{brink_predicting_2022}
Anniek Brink, Jelmer Alsma, Lodewijk~Aam van Attekum, Wichor~M. Bramer, Robert Zietse, Hester Lingsma, and Stephanie~Ce Schuit.
\newblock Predicting inhospital admission at the emergency department: a systematic review.
\newblock \emph{Emergency medicine journal: EMJ}, 39\penalty0 (3):\penalty0 191--198, March 2022.
\newblock ISSN 1472-0213.
\newblock \doi{10.1136/emermed-2020-210902}.

\bibitem[Cava et~al.(2023)Cava, Lett, and Wan]{Cava2023}
William G~La Cava, Elle Lett, and Guangya Wan.
\newblock Fair admission risk prediction with proportional multicalibration.
\newblock Technical report, 2023.
\newblock URL \url{https://proceedings.mlr.press/}.

\bibitem[Chen and Guestrin(2016)]{XGBoost}
Tianqi Chen and Carlos Guestrin.
\newblock Xgboost.
\newblock In \emph{Proceedings of the 22nd ACM SIGKDD International Conference on Knowledge Discovery and Data Mining}, pages 785--794. ACM, 8 2016.
\newblock ISBN 9781450342322.
\newblock \doi{10.1145/2939672.2939785}.

\bibitem[Dennis(2021)]{Dennis2021}
Jeff~A Dennis.
\newblock Racial/ethnic disparities in triage scores among pediatric emergency department fever patients.
\newblock \emph{Pediatric Emergency Care •}, 37, 2021.
\newblock ISSN 0749-5161.
\newblock URL \url{www.pec-online.com}.

\bibitem[Dorogush et~al.(2018)Dorogush, Ershov, and Gulin]{dorogush_catboost_2018}
Anna~Veronika Dorogush, Vasily Ershov, and Andrey Gulin.
\newblock {CatBoost}: gradient boosting with categorical features support, 2018.
\newblock URL \url{https://arxiv.org/abs/1810.11363}.
\newblock Version Number: 1.

\bibitem[Doudareva and Carter(2022)]{doudareva_discrete_2022}
Evgueniia Doudareva and Michael Carter.
\newblock Discrete event simulation for emergency department modelling: {A} systematic review of validation methods.
\newblock \emph{Operations Research for Health Care}, 33:\penalty0 100340, June 2022.
\newblock ISSN 22116923.
\newblock \doi{10.1016/j.orhc.2022.100340}.
\newblock URL \url{https://linkinghub.elsevier.com/retrieve/pii/S2211692322000029}.

\bibitem[Farimani et~al.(2024)Farimani, Karim, Atashi, Tohidinezhad, Bahaadini, Abu-Hanna, and Eslami]{farimani_models_2024}
Raheleh~Mahboub Farimani, Hesam Karim, Alireza Atashi, Fariba Tohidinezhad, Kambiz Bahaadini, Ameen Abu-Hanna, and Saeid Eslami.
\newblock Models to predict length of stay in the emergency department: a systematic literature review and appraisal.
\newblock \emph{BMC Emergency Medicine}, 24\penalty0 (1):\penalty0 54, April 2024.
\newblock ISSN 1471-227X.
\newblock \doi{10.1186/s12873-024-00965-4}.
\newblock URL \url{https://bmcemergmed.biomedcentral.com/articles/10.1186/s12873-024-00965-4}.

\bibitem[Fernandes et~al.(2020)Fernandes, Mendes, Vieira, Leite, Palos, Johnson, Finkelstein, Horng, and Celi]{fernandes_risk_2020}
Marta Fernandes, Rúben Mendes, Susana~M. Vieira, Francisca Leite, Carlos Palos, Alistair Johnson, Stan Finkelstein, Steven Horng, and Leo~Anthony Celi.
\newblock Risk of mortality and cardiopulmonary arrest in critical patients presenting to the emergency department using machine learning and natural language processing.
\newblock \emph{PLOS ONE}, 15\penalty0 (4):\penalty0 e0230876, April 2020.
\newblock ISSN 1932-6203.
\newblock \doi{10.1371/journal.pone.0230876}.
\newblock URL \url{https://dx.plos.org/10.1371/journal.pone.0230876}.

\bibitem[Frazier et~al.(2011)Frazier, Hunt, and Holmes]{frazier_pediatric_2011}
Aisha Frazier, Elizabeth~A. Hunt, and Kathryn Holmes.
\newblock Pediatric cardiac emergencies: {Children} are not small adults.
\newblock \emph{Journal of Emergencies, Trauma, and Shock}, 4\penalty0 (1):\penalty0 89--96, January 2011.
\newblock ISSN 0974-519X.
\newblock \doi{10.4103/0974-2700.76842}.

\bibitem[Geanacopoulos et~al.(2025)Geanacopoulos, Peltz, Melton, Neuman, Gutman, Walsh, Samuels-Kalow, and Michelson]{geanacopoulos_pediatric_2025}
Alexandra~T. Geanacopoulos, Alon Peltz, Katherine Melton, Mark~I. Neuman, Colleen~K. Gutman, Kathleen~E. Walsh, Margaret~E. Samuels-Kalow, and Kenneth~A. Michelson.
\newblock Pediatric {Triage} {Accuracy} in {Pediatric} and {General} {Emergency} {Departments}.
\newblock \emph{Hospital Pediatrics}, 15\penalty0 (1):\penalty0 37--45, January 2025.
\newblock ISSN 2154-1663, 2154-1671.
\newblock \doi{10.1542/hpeds.2024-008063}.
\newblock URL \url{https://publications.aap.org/hospitalpediatrics/article/15/1/37/200006/Pediatric-Triage-Accuracy-in-Pediatric-and-General}.

\bibitem[Gorelick et~al.(2005)Gorelick, Alpern, and Alessandrini]{Gorelick2005}
Marc~H. Gorelick, Elizabeth~R. Alpern, and Evaline~A. Alessandrini.
\newblock A system for grouping presenting complaints: The pediatric emergency reason for visit clusters.
\newblock \emph{Academic Emergency Medicine}, 12:\penalty0 723--731, 8 2005.
\newblock ISSN 1069-6563.
\newblock \doi{10.1197/j.aem.2005.03.530}.

\bibitem[Ha et~al.(2026)Ha, Kappy, Chamberlain, and McKinley]{ha_early_2026}
Trang Ha, Brandon Kappy, James~M. Chamberlain, and Kenneth~W. McKinley.
\newblock Early {Prediction} of {Critical} {Care} {Interventions} {From} {Pediatric} {Emergency} {Department} {Triage}.
\newblock \emph{Hospital Pediatrics}, 16\penalty0 (8):\penalty0 e617--e626, August 2026.
\newblock ISSN 2154-1663, 2154-1671.
\newblock \doi{10.1542/hpeds.2025-009127}.
\newblock URL \url{https://publications.aap.org/hospitalpediatrics/article/16/8/e617/208272/Early-Prediction-of-Critical-Care-Interventions}.

\bibitem[Haimovich et~al.(2025)Haimovich, Berry, and Landon]{haimovich_prolonged_2025}
Adrian~D. Haimovich, Sarah~D. Berry, and Bruce~E. Landon.
\newblock Prolonged {Emergency} {Department} {Stays} for {Older} {US} {Adults}.
\newblock \emph{JAMA Internal Medicine}, 185\penalty0 (8):\penalty0 1037, August 2025.
\newblock ISSN 2168-6106.
\newblock \doi{10.1001/jamainternmed.2025.2006}.
\newblock URL \url{https://jamanetwork.com/journals/jamainternalmedicine/fullarticle/2835685}.

\bibitem[Haque and Zaritsky(2007)]{haque_analysis_2007}
Ikram~U. Haque and Arno~L. Zaritsky.
\newblock Analysis of the evidence for the lower limit of systolic and mean arterial pressure in children:.
\newblock \emph{Pediatric Critical Care Medicine}, 8\penalty0 (2):\penalty0 138--144, March 2007.
\newblock ISSN 1529-7535.
\newblock \doi{10.1097/01.PCC.0000257039.32593.DC}.
\newblock URL \url{https://www.ovid.com/00130478-200703000-00007}.

\bibitem[Hazinski(2012)]{hazinski_nursing_2012}
M.~S.~N. Hazinski.
\newblock \emph{Nursing {Care} of the {Critically} {Ill} {Child}}.
\newblock Mosby, Chantilly, 3rd ed edition, 2012.
\newblock ISBN 978-0-323-02040-4 978-0-323-08603-5.

\bibitem[Hong et~al.(2018)Hong, Haimovich, and Taylor]{hong_predicting_2018}
Woo~Suk Hong, Adrian~Daniel Haimovich, and R.~Andrew Taylor.
\newblock Predicting hospital admission at emergency department triage using machine learning.
\newblock \emph{PLOS ONE}, 13\penalty0 (7):\penalty0 e0201016, July 2018.
\newblock ISSN 1932-6203.
\newblock \doi{10.1371/journal.pone.0201016}.
\newblock URL \url{https://dx.plos.org/10.1371/journal.pone.0201016}.

\bibitem[Joseph et~al.(2022)Joseph, Landry, Kennedy, Baymon, Bukhman, Elhadad, and Sanchez]{Joseph2022}
Joshua~W. Joseph, Alden~M. Landry, Maura Kennedy, Da’Marcus~Eugene Baymon, Alice~K. Bukhman, Noémie Elhadad, and León~D. Sanchez.
\newblock Association of race and ethnicity with triage emergency severity index scores and total visit work relative value units for emergency department patients.
\newblock \emph{JAMA Network Open}, 5\penalty0 (9):\penalty0 e2231769--e2231769, 09 2022.
\newblock ISSN 2574-3805.
\newblock \doi{10.1001/jamanetworkopen.2022.31769}.
\newblock URL \url{https://doi.org/10.1001/jamanetworkopen.2022.31769}.

\bibitem[Ke et~al.(2017)Ke, Meng, Finley, Wang, Chen, Ma, Ye, and Liu]{ke_lightgbm_2017}
Guolin Ke, Qi~Meng, Thomas Finley, Taifeng Wang, Wei Chen, Weidong Ma, Qiwei Ye, and Tie-Yan Liu.
\newblock {LightGBM}: {A} {Highly} {Efficient} {Gradient} {Boosting} {Decision} {Tree}.
\newblock In I.~Guyon, U.~Von Luxburg, S.~Bengio, H.~Wallach, R.~Fergus, S.~Vishwanathan, and R.~Garnett, editors, \emph{Advances in {Neural} {Information} {Processing} {Systems}}, volume~30. Curran Associates, Inc., 2017.
\newblock URL \url{https://proceedings.neurips.cc/paper\_files/paper/2017/file/6449f44a102fde848669bdd9eb6b76fa-Paper.pdf}.

\bibitem[Levin et~al.(2018)Levin, Toerper, Hamrock, Hinson, Barnes, Gardner, Dugas, Linton, Kirsch, and Kelen]{levin_machine-learning-based_2018}
Scott Levin, Matthew Toerper, Eric Hamrock, Jeremiah~S. Hinson, Sean Barnes, Heather Gardner, Andrea Dugas, Bob Linton, Tom Kirsch, and Gabor Kelen.
\newblock Machine-{Learning}-{Based} {Electronic} {Triage} {More} {Accurately} {Differentiates} {Patients} {With} {Respect} to {Clinical} {Outcomes} {Compared} {With} the {Emergency} {Severity} {Index}.
\newblock \emph{Annals of Emergency Medicine}, 71\penalty0 (5):\penalty0 565--574.e2, May 2018.
\newblock ISSN 01960644.
\newblock \doi{10.1016/j.annemergmed.2017.08.005}.
\newblock URL \url{https://linkinghub.elsevier.com/retrieve/pii/S0196064417314427}.

\bibitem[Liu et~al.(2025)Liu, Shu, Li, Zhang, and Chong]{liu_interpretable_2025}
Zheng Liu, Wenqi Shu, Teng Li, Xuan Zhang, and Wei Chong.
\newblock Interpretable machine learning for predicting sepsis risk in emergency triage patients.
\newblock \emph{Scientific Reports}, 15\penalty0 (1):\penalty0 887, January 2025.
\newblock ISSN 2045-2322.
\newblock \doi{10.1038/s41598-025-85121-z}.
\newblock URL \url{https://www.nature.com/articles/s41598-025-85121-z}.

\bibitem[Lundberg and Lee(2017)]{lundberg_unified_2017}
Scott Lundberg and Su-In Lee.
\newblock A {Unified} {Approach} to {Interpreting} {Model} {Predictions}, November 2017.
\newblock URL \url{http://arxiv.org/abs/1705.07874}.
\newblock arXiv:1705.07874 [cs.AI].

\bibitem[Metzger et~al.(2022)Metzger, Allum, Sullivan, Onchiri, and Jones]{Metzger2022}
Peter Metzger, Leyla Allum, Erin Sullivan, Frankline Onchiri, and Maya Jones.
\newblock Racial and language disparities in pediatric emergency department triage.
\newblock \emph{Pediatric Emergency Care •}, 38, 2022.
\newblock ISSN 0749-5161.
\newblock URL \url{www.pec-online.com}.

\bibitem[Milà et~al.(2026)Milà, Coggan, Fine, Barak-Corren, Reis, Aysola, Chaudhari, and La~Cava]{mila_benefit_2026}
Blanca~Romero Milà, Helena Coggan, Andrew~M. Fine, Yuval Barak-Corren, Ben~Y. Reis, Jaya Aysola, Pradip~P. Chaudhari, and William~G. La~Cava.
\newblock The {Benefit} of the {Doubt} {Phenomenon} in {Emergency} {Triage} {Assignment} {Disparities}, February 2026.

\bibitem[Morley et~al.(2018)Morley, Unwin, Peterson, Stankovich, and Kinsman]{morley_emergency_2018}
Claire Morley, Maria Unwin, Gregory~M. Peterson, Jim Stankovich, and Leigh Kinsman.
\newblock Emergency department crowding: {A} systematic review of causes, consequences and solutions.
\newblock \emph{PLOS ONE}, 13\penalty0 (8):\penalty0 e0203316, August 2018.
\newblock ISSN 1932-6203.
\newblock \doi{10.1371/journal.pone.0203316}.
\newblock URL \url{https://dx.plos.org/10.1371/journal.pone.0203316}.

\bibitem[Perng et~al.(2019)Perng, Kao, Kung, Hung, Lai, and Su]{perng_mortality_2019}
Jau-Woei Perng, I.-Hsi Kao, Chia-Te Kung, Shih-Chiang Hung, Yi-Horng Lai, and Chih-Min Su.
\newblock Mortality {Prediction} of {Septic} {Patients} in the {Emergency} {Department} {Based} on {Machine} {Learning}.
\newblock \emph{Journal of Clinical Medicine}, 8\penalty0 (11):\penalty0 1906, November 2019.
\newblock ISSN 2077-0383.
\newblock \doi{10.3390/jcm8111906}.

\bibitem[Poursoltan et~al.(2025)Poursoltan, Cao, Clay, Trimble, Adrid, Pan, Chua, Bell, Longhurst, Zhu, and Singh]{poursoltan_prospective_2025}
Lily Poursoltan, Jie Cao, Brian Clay, Beth Trimble, Leah Adrid, Jeffrey Pan, Andrew Chua, John Bell, Christopher~A. Longhurst, Kevin Zhu, and Karandeep Singh.
\newblock Prospective comparison of econometric, machine learning, and foundation models for forecasting emergency department boarding patients.
\newblock \emph{npj Health Systems}, 2\penalty0 (1):\penalty0 49, December 2025.
\newblock ISSN 3005-1959.
\newblock \doi{10.1038/s44401-025-00054-z}.
\newblock URL \url{https://www.nature.com/articles/s44401-025-00054-z}.

\bibitem[Rabin et~al.(2012)Rabin, Kocher, McClelland, Pines, Hwang, Rathlev, Asplin, Trueger, and Weber]{rabinSolutionsEmergencyDepartment2012}
Elaine Rabin, Keith Kocher, Mark McClelland, Jesse Pines, Ula Hwang, Niels Rathlev, Brent Asplin, N.~Seth Trueger, and Ellen Weber.
\newblock Solutions {{To Emergency Department}} `{{Boarding}}' {{And Crowding Are Underused And May Need To Be Legislated}}.
\newblock \emph{Health Affairs}, 31\penalty0 (8):\penalty0 1757--1766, August 2012.
\newblock ISSN 0278-2715.
\newblock \doi{10.1377/hlthaff.2011.0786}.

\bibitem[Raita et~al.(2019)Raita, Goto, Faridi, Brown, Camargo, and Hasegawa]{raita_emergency_2019}
Yoshihiko Raita, Tadahiro Goto, Mohammad~Kamal Faridi, David F.~M. Brown, Carlos~A. Camargo, and Kohei Hasegawa.
\newblock Emergency department triage prediction of clinical outcomes using machine learning models.
\newblock \emph{Critical Care}, 23\penalty0 (1):\penalty0 64, February 2019.
\newblock ISSN 1466-609X.
\newblock \doi{10.1186/s13054-019-2351-7}.

\bibitem[{Robert Graham Center - Policy Studies in Family Medicine \& Primary Care}(2018)]{GrahamCenter}
{Robert Graham Center - Policy Studies in Family Medicine \& Primary Care}.
\newblock Social deprivation index ({SDI}), November 2018.
\newblock URL \url{https://www.graham-center.org/maps-data-tools/social-deprivation-index.html}.

\bibitem[Rust et~al.(2023)Rust, Gorham, Bambach, Bode, Maa, Hoffman, and Rust]{rust_deterioration_2023}
Laura O.~H. Rust, Tyler~J. Gorham, Sven Bambach, Ryan~S. Bode, Tensing Maa, Jeffrey~M. Hoffman, and Steven~W. Rust.
\newblock The {Deterioration} {Risk} {Index}: {Developing} and {Piloting} a {Machine} {Learning} {Algorithm} to {Reduce} {Pediatric} {Inpatient} {Deterioration}*.
\newblock \emph{Pediatric Critical Care Medicine}, 24\penalty0 (4):\penalty0 322--333, April 2023.
\newblock ISSN 1529-7535.
\newblock \doi{10.1097/PCC.0000000000003186}.
\newblock URL \url{https://journals.lww.com/10.1097/PCC.0000000000003186}.

\bibitem[Sax et~al.(2025)Sax, Warton, Mark, and Reed]{sax_emergency_2025}
Dana~R. Sax, E.~Margaret Warton, Dustin~G. Mark, and Mary~E. Reed.
\newblock Emergency {Department} {Triage} {Accuracy} and {Delays} in {Care} for {High}-{Risk} {Conditions}.
\newblock \emph{JAMA Network Open}, 8\penalty0 (5):\penalty0 e258498, May 2025.
\newblock ISSN 2574-3805.
\newblock \doi{10.1001/jamanetworkopen.2025.8498}.
\newblock URL \url{https://jamanetwork.com/journals/jamanetworkopen/fullarticle/2833434}.

\bibitem[Sax et~al.(2026)Sax, Warton, Mark, Vitale-McDowell, DiLena, Rauchwerger, and Reed]{sax_association_2026}
Dana~R. Sax, E.~Margaret Warton, Dustin~G. Mark, Tina~J. Vitale-McDowell, Daniel~D. DiLena, Adina~S. Rauchwerger, and Mary~E. Reed.
\newblock Association {Between} {Emergency} {Department} {Undertriage} or {Overtriage} {With} {Timeliness} of {Care} and {Patient} {Outcomes}.
\newblock \emph{Annals of Emergency Medicine}, 87\penalty0 (6):\penalty0 723--734, June 2026.
\newblock ISSN 01960644.
\newblock \doi{10.1016/j.annemergmed.2025.11.018}.
\newblock URL \url{https://linkinghub.elsevier.com/retrieve/pii/S0196064425013861}.

\bibitem[Strutz et~al.(2025)Strutz, Liang, Carey, Bashiri, Jani, Gilbert, Fitzgerald, Kuehnel, Dewan, Sanchez-Pinto, Edelson, Afshar, Churpek, and Mayampurath]{strutz_machine_2025}
Sierra Strutz, Huan Liang, Kyle Carey, Fereshteh Bashiri, Priti Jani, Emily Gilbert, Julie~L. Fitzgerald, Nicholas Kuehnel, Maya Dewan, L.~Nelson Sanchez-Pinto, Dana Edelson, Majid Afshar, Matthew Churpek, and Anoop Mayampurath.
\newblock Machine {Learning} for {Predicting} {Critical} {Events} {Among} {Hospitalized} {Children}.
\newblock \emph{JAMA network open}, 8\penalty0 (5):\penalty0 e2513149, May 2025.
\newblock ISSN 2574-3805.
\newblock \doi{10.1001/jamanetworkopen.2025.13149}.

\bibitem[Sun et~al.(2021)Sun, Bourgeois, Haneuse, Hernández-Díaz, Landon, Bateman, and Huybrechts]{Sun2021}
Jenny~W Sun, Florence~T Bourgeois, Sebastien Haneuse, Sonia Hernández-Díaz, Joan~E Landon, Brian~T Bateman, and Krista~F Huybrechts.
\newblock Development and validation of a pediatric comorbidity index.
\newblock \emph{American Journal of Epidemiology}, 190:\penalty0 918--927, 5 2021.
\newblock ISSN 0002-9262.
\newblock \doi{10.1093/aje/kwaa244}.

\bibitem[Vallée(2026)]{vallee_patient-level_2026}
Alexandre Vallée.
\newblock Patient-level, {Temporal}, and {Dynamic} {Operational} {Indicators} of {Emergency} {Department} {Prolonged} {Length} of {Stay}: {A} {Retrospective} {Cohort} {Study}.
\newblock \emph{Archives of Academic Emergency Medicine}, 14\penalty0 (1):\penalty0 e25, 2026.
\newblock ISSN 2645-4904.
\newblock \doi{10.22037/aaem.v14i1.3048}.

\bibitem[Wolf et~al.(2023)Wolf, Ceci, McCallum, and Brecher]{wolfEmergencySeverityIndex2023}
Lisa Wolf, Katrina Ceci, Danielle McCallum, and Deena Brecher.
\newblock \emph{Emergency {{Severity Index Handbook Fifth Edition}}}.
\newblock Emergency Nurses Association, 2023.

\bibitem[Wolf et~al.(2025)Wolf, Delao, Jodelka, and Simon]{Wolf2025}
Lisa Wolf, Altair Delao, Francine~M. Jodelka, and Claire Simon.
\newblock Determining emergency severity index acuity: Key triage elements identified by emergency nurses.
\newblock \emph{Journal of Emergency Nursing}, 51\penalty0 (3):\penalty0 472--479, 2025.
\newblock ISSN 0099-1767.
\newblock \doi{https://doi.org/10.1016/j.jen.2024.11.003}.
\newblock URL \url{https://www.sciencedirect.com/science/article/pii/S0099176724003337}.

\bibitem[Wright et~al.(1992)Wright, Erwin, Blanton, and Covington]{wright_fast_1992}
Seth~W. Wright, Terri~L. Erwin, Donald~M. Blanton, and Charlotte~M. Covington.
\newblock Fast track in the emergency department: {A} one-year experience with nurse practitioners.
\newblock \emph{The Journal of Emergency Medicine}, 10\penalty0 (3):\penalty0 367--373, May 1992.
\newblock ISSN 07364679.
\newblock \doi{10.1016/0736-4679(92)90345-T}.
\newblock URL \url{https://linkinghub.elsevier.com/retrieve/pii/073646799290345T}.

\bibitem[Wuerz et~al.(2000)Wuerz, Milne, Eitel, Travers, and Gilboy]{Wuerz2000}
Richard~C. Wuerz, Leslie~W. Milne, David~R. Eitel, Debbie Travers, and Nicki Gilboy.
\newblock Reliability and validity of a new five-level triage instrument.
\newblock \emph{Academic Emergency Medicine}, 7\penalty0 (3):\penalty0 236--242, 2000.
\newblock \doi{https://doi.org/10.1111/j.1553-2712.2000.tb01066.x}.
\newblock URL \url{https://onlinelibrary.wiley.com/doi/abs/10.1111/j.1553-2712.2000.tb01066.x}.

\end{thebibliography}

\end{document}